\documentclass{article}

\PassOptionsToPackage{numbers,sort&compress}{natbib}
\usepackage[preprint]{neurips_2026}

\usepackage[utf8]{inputenc}
\usepackage[T1]{fontenc}
\usepackage{amsmath,amssymb}
\usepackage{graphicx}
\usepackage{booktabs}
\usepackage{multirow}
\usepackage{pifont}
\usepackage{xspace}
\usepackage[normalem]{ulem}
\usepackage{microtype}
\usepackage{xcolor}
\usepackage{url}
\usepackage[hidelinks]{hyperref}
\usepackage[capitalize,noabbrev]{cleveref}

\graphicspath{{figures/}}
\newcommand{\methodName}{3BG\xspace}

\title{How Much Do Human Body Priors Inform 3D Gaze?}

\author{%
  Chuhan Jiao \quad Xiaofu Jin \quad Yao Wang \quad Andreas Bulling \\
  University of Stuttgart
}

\begin{document}

\maketitle

\begin{abstract}
Reconstructing coherent 3D human behaviour from everyday monocular video -- capturing both how a person moves and where they look -- is essential for virtual reality, character animation, and embodied robotics.
While monocular 3D human mesh recovery (HMR) models now predict accurate 3D pose and shape from a single image, 3D gaze estimation still relies on visible frontal faces, large-scale head-crop weak supervision, or complex multi-modal pipelines requiring scene context, depth maps, and multiple crops.
We revisit 3D gaze estimation from a body-centric perspective: can a pretrained 3D HMR model also serve as a foundation for gaze estimation?
Our key insight is that its reconstructed body geometry provides a structural prior for gaze even when facial cues are unavailable, while its visual features supply complementary appearance cues, especially when the face is visible.
Building on these representations, we introduce 3D Body Gaze (\methodName), a lightweight, backbone-agnostic dual-stream gaze decoder that extends frozen HMR models to jointly recover 3D body meshes and gaze from a single person crop in one forward pass.
Working in the backbone's native 3D head frame, \methodName pairs a pixel-free 3D skeleton stream with a visual stream, supervises each stream purely with von Mises-Fisher (vMF) negative log-likelihood, and combines their directional estimates in closed form via concentration-weighted spherical fusion.
Evaluated across two distinct frozen HMR representatives using only standard single-dataset supervision, \methodName with \textsc{SAM 3D Body} achieves $11.4^\circ$ on GFIE, $16.6^\circ$ on zero-shot CAD-120, and $18.5^\circ$ on GAFA, outperforming every compared baseline across all three benchmarks, including multi-modal pipelines and head-crop models pre-trained on millions of pseudo-labelled web heads. With \textsc{CameraHMR}, \methodName reaches $12.2^\circ$ on GFIE, $15.5^\circ$ on CAD-120, and $19.3^\circ$ on GAFA, surpassing every compared standard-trained baseline on CAD-120 and GAFA and ranking second only to our skeleton-matched Pose2Gaze on GFIE.
By accurately recovering 3D gaze across frontal, occluded, and back-facing views while leaving the full 3D body mesh untouched, \methodName provides a plug-and-play single-pass perception interface for digital human capture and scalable third-person video learning in robotics.
\end{abstract}

\begin{figure}[t]
  \centering
  \includegraphics[width=\textwidth]{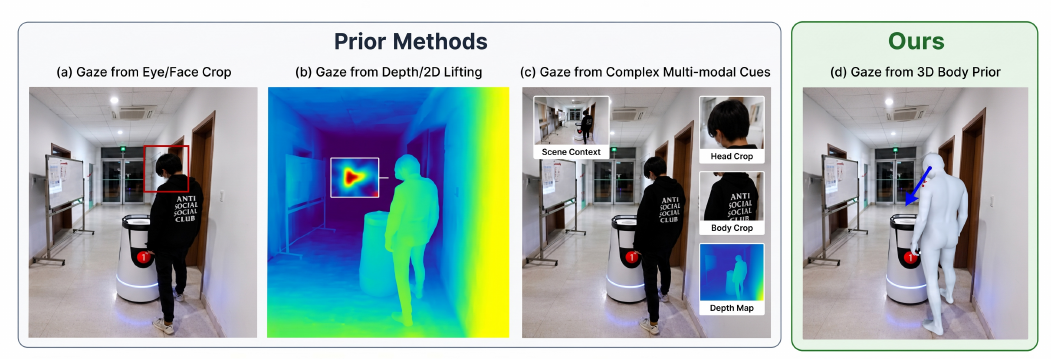}
  \caption{
  \textbf{Recovering 3D gaze from a 3D human body prior on a rear-view example where the face is unseen.}
  \textbf{Prior methods (left three):} eye/face-crop estimators fail when facial cues disappear under occlusion or rear viewpoints; depth-based 2D lifting relies on ground-truth depth or error-prone monocular depth estimation that corrupts the lifted 3D direction; and complex multi-modal pipelines require scene context, depth maps, and multiple crops while remaining disconnected from 3D human reconstruction.
  \textbf{Ours (right):} 3D Body Gaze (\methodName) leverages a 3D body prior to recover accurate 3D gaze together with the 3D body mesh directly from a single person crop, without scene context, depth maps, or separate face detectors, even when the person faces away from the camera.
  Jointly capturing synchronised 3D body pose and 3D gaze from everyday third-person video directly enables expressive eye-head-body animation for virtual reality, telepresence, and digital humans, as well as scalable human demonstration learning for embodied robotics.}
  \label{fig:teaser}
\end{figure}

\section{Introduction}
\label{sec:intro}

Reconstructing coherent 3D human behaviour from everyday monocular video, capturing both how a person moves and where they look, is foundational to interactive graphics and embodied AI alike.
Recent monocular 3D human mesh recovery (HMR) models recover accurate 3D pose and shape from a single image~\cite{patel2025camerahmr,sarandi2024neural,wang2025prompthmr,yang2026sam3dbody}, yet bodies without gaze remain incomplete.
In virtual reality, telepresence, and character animation, realistic 3D gaze conveys attention, intention, and social presence~\cite{ruhland2015review}.
In humanoid robotics and embodied learning, synchronised human gaze and full-body motion underpin interaction-aware navigation~\cite{chen2026roboline} and manipulation intent~\cite{li2026gazevla}.
However, capturing synchronised human gaze and full-body pose in egocentric settings relies on wearable eye trackers paired with specialised motion-capture systems~\cite{nymeria24,nymeriaplus26}, which are costly and difficult to scale.
Because recent studies such as EgoScale~\cite{zheng2026egoscale} demonstrate strong scaling gains from diverse human demonstrations, third-person internet videos offer a natural scaling pathway, provided we can recover 3D gaze jointly with 3D body pose from ordinary monocular footage.

Existing 3D gaze estimators struggle to meet this requirement (\cref{fig:teaser}, left).
Appearance-based methods regress gaze from eye, face, or head crops and degrade sharply under occlusion, low resolution, or rear viewpoints~\cite{kellnhofer2019gaze360,zhang2015appearance,zhang2017mpiigaze}.
Even recent head-crop models enhanced with 2D gaze-following weak supervision~\cite{vuillecard2025enhancing}, reward-guided semi-supervision~\cite{qu2026omnigaze}, or pre-training on millions of pseudo-labelled web heads~\cite{li2026flexgaze} still lose accuracy sharply whenever the face is hidden or turned away.
Conversely, multi-modal pipelines handle unconstrained scenes by combining global scene context~\cite{catalini2026gazed,hu2023gfie,kawana2025ga3ce}, hierarchical crops~\cite{nonaka2022dynamic}, and depth maps~\cite{hu2023gfie,toaiari2024upper}.
In practice, ground-truth depth is rarely available in everyday videos, forcing reliance on monocular depth estimation whose prediction errors directly corrupt 3D gaze directions, while these heavy multi-stage pipelines remain disconnected from monocular 3D human mesh recovery.

We revisit 3D gaze estimation from a body-centric perspective (\cref{fig:teaser}, right): can a pretrained 3D HMR model also serve as a foundation for gaze estimation, and how much does its body prior inform 3D gaze?
Cognitive and computational studies establish that gaze is closely coordinated with head orientation~\cite{hu2019sgaze,sidenmark2019eye,stahl1999amplitude}, hand and wrist behaviour~\cite{hu2025hoigaze,jiao2025hagi++,johansson2001eye}, and full-body posture~\cite{hu2024pose2gaze}, while fine eye-in-head deviations remain closely coupled to head pose~\cite{sidenmark2019eye,jiao2025hagi++} and local facial appearance whenever the head is visible~\cite{zhang2015appearance}.
Our key insight is that a pretrained HMR model already provides complementary geometric and visual cues for gaze estimation.
Its reconstructed body geometry offers a structural prior for gaze even when facial cues are unavailable, while its visual features supply appearance cues, especially when the face is visible.

Building on these representations, we introduce 3D Body Gaze (\methodName), a lightweight, backbone-agnostic dual-stream gaze decoder that extends frozen HMR models to jointly recover 3D body meshes and gaze from a single person crop.
Because \methodName depends only on standard 3D human outputs and image-encoder features common to monocular HMR architectures, it transfers unchanged across distinct frozen HMR backbones, which we verify on both \textsc{CameraHMR}~\cite{patel2025camerahmr} and \textsc{SAM 3D Body}~\cite{yang2026sam3dbody}.
First, because regressing gaze directly in camera coordinates entangles intrinsic eye-body coordination with dataset-specific camera viewpoints, both streams predict gaze in the backbone's native 3D head frame before rotating back to camera space, improving cross-view and cross-dataset generalisation.
Second, to prevent frontal facial textures from overshadowing body geometry during training, a pixel-free 3D skeleton stream and a clean visual stream decode complementary cues in parallel via cross-attention.
Third, because visual reliability varies sharply between frontal close-ups and occluded or back-facing views, we supervise each stream with a directional von Mises--Fisher (vMF) negative log-likelihood so that each branch predicts both a direction and its per-frame confidence, enabling closed-form concentration-weighted spherical fusion at inference.
Finally, keeping the HMR backbone completely frozen leaves the reconstructed 3D body mesh untouched, eliminating separate gaze detectors or post-hoc mesh alignment and delivering synchronised 3D gaze and full-body pose in a single forward pass.

Evaluated across GFIE~\cite{hu2023gfie}, zero-shot CAD-120~\cite{koppula2013learning}, and the challenging wide-area multi-camera GAFA benchmark~\cite{nonaka2022dynamic} using only standard single-dataset supervision, \methodName sets new monocular state-of-the-art accuracy from a single person crop.
With frozen \textsc{SAM 3D Body}, \methodName achieves $11.4^\circ$, $16.6^\circ$, and $18.5^\circ$, reducing 3D angular error by $7.3\%$ over GA3CE on GFIE, $6.7\%$ on CAD-120, and $5.1\%$ on GAFA relative to the strongest compared standard-trained baselines, while also surpassing our skeleton-matched Pose2Gaze baseline by $2.8\%$ on GFIE alongside million-scale weakly supervised head-crop models and multi-modal pipelines.
With frozen \textsc{CameraHMR}, \methodName reaches $12.2^\circ$ on GFIE, $15.5^\circ$ on CAD-120 for a $12.9\%$ error reduction over the best compared baseline, and $19.3^\circ$ on GAFA, surpassing every compared standard-trained baseline on CAD-120 and GAFA and ranking second only to our skeleton-matched Pose2Gaze on GFIE.
Controlled comparisons further show that 3D body pose alone already matches million-scale head-crop models on GFIE, and upgrading the frozen 3D body prior yields substantial in-domain improvements without extra gaze labels.
By recovering synchronised 3D body pose and 3D gaze from third-person videos in a single pass, \methodName directly supports expressive avatar animation in virtual reality and scalable human demonstration capture for embodied robotics.

Our contributions are three-fold:
\begin{enumerate}
    \item We propose 3D Body Gaze (\methodName), a lightweight, backbone-agnostic dual-stream gaze decoder attachable to any frozen pretrained 3D HMR model, jointly recovering 3D gaze and untouched 3D body meshes from a single person crop in a single pass.
    \item We formulate \methodName in the canonical 3D head frame, pairing a pixel-free 3D skeleton stream with a clean visual stream under pure per-branch vMF supervision and closed-form concentration-weighted spherical fusion.
    \item Across \textsc{CameraHMR} and \textsc{SAM 3D Body} on GFIE, zero-shot CAD-120, and GAFA, we demonstrate strong single-crop accuracy, with \methodName on \textsc{SAM 3D Body} outperforming complex multi-modal, depth-dependent, and million-scale head-crop baselines across all three benchmarks, and establish key takeaways: strong 3D body priors provide stronger occlusion and rear-view robustness than scaling head-crop weak supervision, informative body cues shift systematically with activity, and in-domain 3D gaze accuracy improves directly with upstream 3D body-prior quality.
\end{enumerate}

\section{Related Work}
\label{sec:related}

\subsection{3D Gaze Estimation}
Early 3D gaze estimation relied on geometric modelling of corneal reflections and 3D eyeball structure~\cite{hennessey2006single_geo,lee20123d_geo,zhu2005eye_geo}, offering high accuracy under controlled lighting but requiring user-specific calibration and specialised sensors.
Deep appearance-based methods instead regress 3D gaze directly from eye, face, or head crops~\cite{fischer2018rt,kellnhofer2019gaze360,zhang2015appearance,zhang2017s,zhang2017mpiigaze}, yet degrade rapidly under partial occlusion, low resolution, or large viewing distances where ocular appearance vanishes.
Recent head-crop frameworks improve generalisation via 2D gaze-following weak supervision~\cite{vuillecard2025enhancing}, reward-guided semi-supervision~\cite{qu2026omnigaze}, or pre-training on millions of pseudo-labelled web heads~\cite{li2026flexgaze}, yet still degrade sharply whenever the face is hidden or turned away.

A parallel line addresses 2D gaze following in the image plane~\cite{gupta2022modular,recasens2015they,ryan2025gaze,tafasca2024sharingan}, predicting 2D target heatmaps from scene images and head cues.
However, lifting 2D targets into 3D gaze directions is ill-posed without scene depth, and ground-truth depth is rarely available in everyday monocular videos, forcing pipelines to rely on monocular depth estimation whose prediction errors directly corrupt 3D gaze directions.
Recent everyday 3D estimators therefore combine global scene context, hierarchical crops, and additional geometric cues, including sensor depth in GFIE~\cite{hu2023gfie}, sensor or predicted depth in GA3CE~\cite{kawana2025ga3ce}, and 2D pose with scene context in GazeD~\cite{catalini2026gazed}, introducing substantial multi-stage pipeline complexity and, when depth is required, sensitivity to depth errors.
In contrast, \methodName operates on a single person crop, reusing frozen 3D HMR representations to recover accurate 3D gaze without scene images, depth maps, or separate face detectors.

\subsection{Eye-Body Coordination and 3D Human Priors}
Cognitive and behavioural studies establish that eye movements are closely coordinated with head orientation~\cite{sidenmark2019eye,stahl1999amplitude} and hand-object manipulation~\cite{johansson2001eye}.
Exploiting this coupling, prior works predict gaze from head motion~\cite{hu2020dgaze,hu2021fixationnet,jiao2025hagi}, wrist trajectories~\cite{jiao2025hagi++}, hand-object interaction geometry~\cite{hu2025hoigaze}, and temporal full-body pose sequences~\cite{hu2024pose2gaze}.
In appearance-based settings, Zhang et al.~\cite{zhang2015appearance} incorporated head pose alongside eye crops, Nonaka et al.~\cite{nonaka2022dynamic} modelled temporal eye-head-body dynamics in multi-camera surveillance videos, and GazeD~\cite{catalini2026gazed} jointly diffused 3D body pose and 3D gaze conditioned on 2D pose and global scene context.
While Pose2Gaze~\cite{hu2024pose2gaze} demonstrates the predictive power of 3D body pose alone, discarding visual cues limits precision whenever the face or eyes are clearly visible.

Meanwhile, monocular 3D HMR models~\cite{patel2025camerahmr,sarandi2024neural,wang2025prompthmr,yang2026sam3dbody} now recover accurate 3D skeletons and meshes from unconstrained single images while leaving 3D gaze unmodelled.
Rather than regenerating body pose from scratch or conditioning on global scenes~\cite{catalini2026gazed}, \methodName performs lightweight, backbone-agnostic dual-stream decoding on top of any frozen 3D HMR model~\cite{patel2025camerahmr,yang2026sam3dbody}, preserving the 3D body mesh untouched in a single forward pass.

\section{Method}
\label{sec:method}

\begin{figure}[t]
    \centering
    \includegraphics[width=\textwidth]{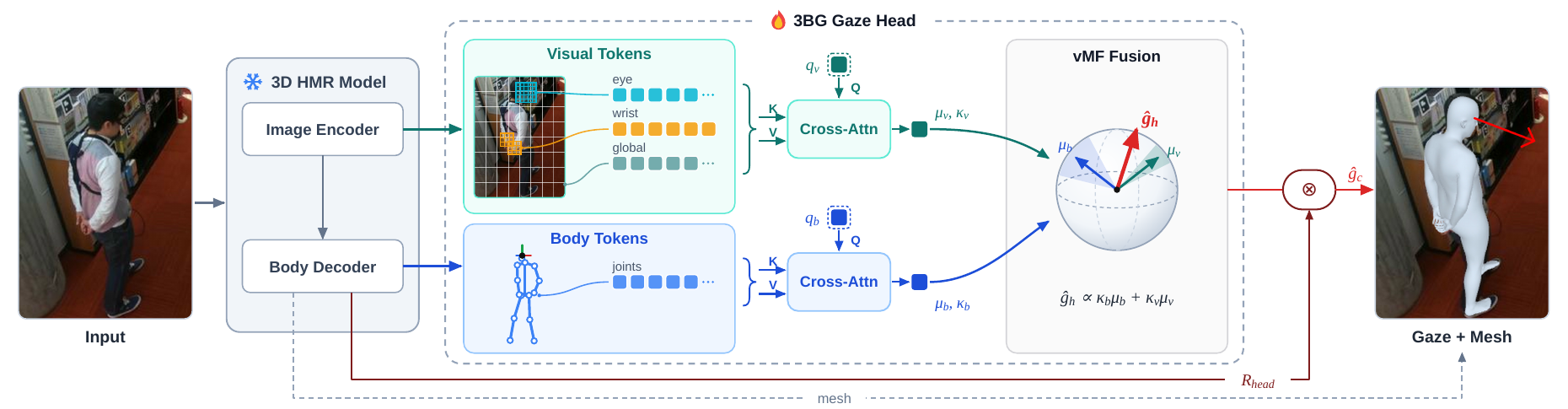}
    \caption{Overview of \methodName. Attached behind any frozen pretrained 3D HMR model on a single person crop, \methodName reuses the 3D skeleton, canonical head frame $\mathbf{R}_{\text{head}}$, and clean image-encoder feature map while leaving the 3D body mesh untouched. To decouple eye-body coordination from camera viewpoints, our gaze head decodes a pixel-free 3D skeleton stream ($\mathbf{q}_b$) and a clean visual stream ($\mathbf{q}_v$, eye, wrist, and global tokens) in parallel within $\mathbf{R}_{\text{head}}$, and fuses $(\boldsymbol{\mu}_b,\kappa_b)$ and $(\boldsymbol{\mu}_v,\kappa_v)$ in closed form ($\hat{\mathbf{g}}_h \propto \kappa_b\boldsymbol{\mu}_b + \kappa_v\boldsymbol{\mu}_v$) before rotating by $\mathbf{R}_{\text{head}}$ to $\hat{\mathbf{g}}_c$.}
    \label{fig:method}
\end{figure}

Human gaze is closely coordinated with head orientation, upper-body posture, and hand-object action~\cite{stahl1999amplitude,johansson2001eye,sidenmark2019eye,hu2024pose2gaze}, providing a strong structural prior when facial cues are obscured or absent, whereas visible appearance resolves fine eye-in-head deviations and local visual context.
Because any pretrained monocular 3D HMR model already pairs a 3D body decoder with a pretrained image encoder, it naturally supplies both structured 3D geometry and reusable visual features from a single person crop.
We formulate 3D Body Gaze (\methodName) as a lightweight, backbone-agnostic gaze decoder attached behind any frozen 3D HMR model (\cref{fig:method}), pairing a pixel-free 3D body-prior stream and a clean visual stream inside the backbone's native 3D head frame.

\subsection{Backbone-Agnostic HMR Interface and Canonical Head Frame}
\label{sec:formulation}

Given a person crop $\mathbf{I}_b$ from an RGB image, our goal is to predict a unit camera-frame 3D gaze vector $\hat{\mathbf{g}}_c \in \mathbb{S}^2$ while leaving the reconstructed 3D body mesh untouched and remaining independent of any specific HMR architecture.
Because monocular HMR models differ widely in their image backbones and parametric body representations, coupling a gaze decoder to backbone-specific internals would prevent plug-and-play transfer.
Instead, \methodName treats any frozen pretrained 3D HMR model as a general front end exposing three standard outputs shared across HMR architectures: a camera-aligned canonical 3D head rotation $\mathbf{R}_{\text{head}} \in SO(3)$, a set of $J$ standard 3D body keypoints $\{\mathbf{p}_j\}_{j=1}^{J}$, and the clean spatial feature map $\mathbf{F} \in \mathbb{R}^{H \times W \times C}$ from the frozen image encoder prior to pose regression.
Keeping the entire HMR backbone frozen prevents gaze training from distorting pretrained 3D human representations and guarantees that the output 3D body mesh remains unchanged.

Prior 3D gaze estimators often regress vectors directly in camera coordinates~\cite{hu2023gfie}, entangling intrinsic eye-body coordination with dataset-specific camera elevation, roll, and viewpoints, predict in eye- or face-normalised frames~\cite{fischer2018rt,kellnhofer2019gaze360} that still depend on head-region appearance and degrade when facial cues vanish, or transform into a view-aligned egocentric space built from estimated 3D scene context~\cite{kawana2025ga3ce}.
To remove this viewpoint bias without an external head-pose estimator, \methodName anchors both decoding streams in the backbone's native 3D head frame $\mathbf{R}_{\text{head}}$.
Once a head-frame gaze direction $\hat{\mathbf{g}}_h \in \mathbb{S}^2$ is predicted, we rotate it back to camera coordinates via
\begin{equation}
\hat{\mathbf{g}}_c = \mathbf{R}_{\text{head}}\,\hat{\mathbf{g}}_h.
\label{eq:head_to_cam}
\end{equation}
Expressing predictions in $\mathbf{R}_{\text{head}}$ maps identical eye-body configurations to consistent targets regardless of camera placement or subject distance, improving cross-view and cross-dataset generalisation.

\subsection{Pixel-Free 3D Body-Prior Stream}
\label{sec:body_stream}

Head orientation, torso heading, and wrist placement carry strong predictive signal for 3D gaze during manipulation and locomotion~\cite{hu2024pose2gaze,hu2025hoigaze,jiao2025hagi++}, providing a reliable geometric prior under occlusion or rear viewpoints.
However, concatenating visual and skeletal tokens inside a single shared decoder allows frontal face textures to dominate optimisation, weakening reliance on body geometry when visual cues degrade.
We therefore isolate a pixel-free body-prior stream operating purely on the 3D skeleton from the frozen HMR decoder.

Specifically, we select $J$ standard non-finger body keypoints covering the head, upper body, and lower body, centre them at the 3D eye midpoint $\mathbf{c}_e$, rotate them into $\mathbf{R}_{\text{head}}$, and normalise by the Euclidean shoulder width $s_{\text{sh}}$:
\begin{equation}
\tilde{\mathbf{p}}_j = \frac{\mathbf{R}_{\text{head}}^{\top}(\mathbf{p}_j - \mathbf{c}_e)}{s_{\text{sh}}}, \qquad j \in \{1,\dots,J\}.
\label{eq:skel_norm}
\end{equation}
To account for partial crop truncation without introducing pixels into this stream, each normalised joint is paired with a compact crop-boundary visibility descriptor, detailed in the supplementary material, and projected into a joint token.
Because informative body parts shift across activities, such as wrists in manipulation versus the torso in locomotion, uniform pooling blurs task-specific structure.
We aggregate the $J$ joint tokens with a learnable query $\mathbf{q}_b$ via $N$ pre-norm cross-attention blocks, decoding a head-frame unit direction $\boldsymbol{\mu}_b \in \mathbb{S}^2$ and scalar concentration $\kappa_b > 0$.

\subsection{Clean Visual Stream}
\label{sec:vis_stream}

3D skeleton geometry alone cannot resolve fine eye-in-head deviations when the face is visible~\cite{sidenmark2019eye} or capture local visual context around the person.
We therefore attach a parallel visual stream to the frozen HMR image encoder.
Because modern HMR backbones such as \textsc{SAM 3D Body}~\cite{yang2026sam3dbody} often inject camera-ray or bounding-box conditioning before their pose decoder, tapping ray-conditioned decoder tokens risks leaking camera-placement shortcuts.
Instead, \methodName taps the single \emph{clean} final normalised visual encoder feature map $\mathbf{F}$ immediately before pose-decoder conditioning.

However, naively pooling $\mathbf{F}$ into a single global vector blurs small facial and hand regions, while running a separate face detector or secondary crop breaks our single-pass design.
To preserve both fine local detail and broader visual context from the same feature map $\mathbf{F}$, we extract two complementary visual token groups.
First, to preserve fine detail around gaze-critical body regions, we project the frozen 3D eye midpoint and left/right wrists onto $\mathbf{F}$ and bilinearly sample adaptive local region-of-interest (RoI) grids around the eyes and wrists, zeroing and masking out-of-crop or behind-camera anchors.
Second, to retain whole-person appearance and surrounding visual context, we average-pool $\mathbf{F}$ into a compact grid of \emph{global grid tokens}.
Because cross-attention operates over variable-length token sets, a mirrored $N$-block decoder with learnable query $\mathbf{q}_v$ attends over these RoI and global tokens to predict a head-frame unit direction $\boldsymbol{\mu}_v \in \mathbb{S}^2$ and scalar concentration $\kappa_v > 0$.

\subsection{Per-Branch vMF Supervision and Closed-Form Fusion}
\label{sec:vmf_fusion}

Appearance reliability fluctuates sharply from frontal close-ups to distant or rear views, so deterministic cosine regression with equal-weight averaging cannot adapt per frame.
We parameterise each stream's output $(\boldsymbol{\mu}, \kappa)$ as a 3D von Mises--Fisher (vMF) density~\cite{mardia2009directional},
\begin{equation}
p(\mathbf{g} \mid \boldsymbol{\mu}, \kappa) = \frac{\kappa}{4\pi \sinh \kappa}\,\exp\!\bigl(\kappa\,\boldsymbol{\mu}^{\top}\mathbf{g}\bigr),
\label{eq:vmf_density}
\end{equation}
which allows each branch to report both its preferred direction $\boldsymbol{\mu}\in\mathbb{S}^2$ and its per-frame directional precision $\kappa>0$.

We train only the lightweight gaze decoder with pure per-branch exact 3D vMF negative log-likelihood in the head frame, using no concentration regularisation or auxiliary fusion loss:
\begin{equation}
\mathcal{L} = \mathcal{L}_{\text{vMF}}(\boldsymbol{\mu}_b, \kappa_b; \mathbf{g}_h) + \mathcal{L}_{\text{vMF}}(\boldsymbol{\mu}_v, \kappa_v; \mathbf{g}_h),
\label{eq:loss}
\end{equation}
where $\mathbf{g}_h = \mathbf{R}_{\text{head}}^{\top}\mathbf{g}_c$ is the head-frame ground-truth gaze vector and, dropping constants independent of $(\boldsymbol{\mu}, \kappa)$, each branch loss takes the numerically stable form
\begin{equation}
\mathcal{L}_{\text{vMF}}(\boldsymbol{\mu}, \kappa; \mathbf{g}_h) = \kappa\bigl(1 - \boldsymbol{\mu}^{\top}\mathbf{g}_h\bigr) - \log \kappa + \log\!\bigl(1 - e^{-2\kappa}\bigr).
\label{eq:vmf_nll}
\end{equation}
Independent per-branch supervision keeps the body-prior stream accurate during joint training while calibrating each branch's concentration $\kappa$ directly against angular error: ambiguous frames yield smaller $\kappa$, reducing gradient noise and preventing overconfident predictions.

At inference, multiplying the two 3D vMF densities on $\mathbb{S}^2$ yields an exact vMF distribution proportional to $\exp\bigl((\kappa_b\boldsymbol{\mu}_b + \kappa_v\boldsymbol{\mu}_v)^{\top}\mathbf{g}\bigr)$, whose mode gives a closed-form concentration-weighted fusion (product of vMF experts, PoE):
\begin{equation}
\hat{\mathbf{g}}_h = \frac{\kappa_b\,\boldsymbol{\mu}_b + \kappa_v\,\boldsymbol{\mu}_v}{\|\kappa_b\,\boldsymbol{\mu}_b + \kappa_v\,\boldsymbol{\mu}_v\|_2},
\label{eq:vmf_fusion}
\end{equation}
followed by \cref{eq:head_to_cam}.
When facial cues are obscured and $\kappa_v$ drops, the fused estimate shifts weight automatically toward the steadier body-prior stream without learned gating heuristics.

\section{Experiments}
\label{sec:exp}

\begin{table}[t]
    \centering
    \caption{Evaluation on GFIE and zero-shot CAD-120 (3D mean angular error, MAE, in degrees). Best results among standard GFIE-trained methods are in \textbf{bold}, second-best \uline{underlined}. gt: ground truth, pred: predicted depth, Crop$_H$: head crop, Crop$_B$: body crop.}
    \label{table:gfie}
    \footnotesize
    \begin{tabular}{lccccccc}
    \toprule
    \textbf{Method} & \textbf{Scene} & \textbf{Depth} & \textbf{2D Gaze} & \textbf{Crop$_H$} & \textbf{Crop$_B$} & \textbf{GFIE $\downarrow$} & \textbf{CAD-120 $\downarrow$}\\
    \midrule
    Random & & & & & & 84.4 & 70.3\\
    Centre & & & & & & 87.2 & 75.9 \\
    \midrule
    GazeFollow~\cite{recasens2015they} & \ding{52} & gt & \ding{52} & \ding{52} & & 41.5 & 44.1\\
    Lian et al.~\cite{lian2018believe} & \ding{52} & gt & \ding{52} & \ding{52} & & 26.7 & 34.8 \\
    Rt-Gene~\cite{fischer2018rt} & & & & \ding{52} & & 21.0 & 26.5\\
    Gaze360~\cite{kellnhofer2019gaze360} & & & & \ding{52} & & 19.8 & 20.6\\
    Chong et al.~\cite{chong2020detecting} & \ding{52} & gt & \ding{52} & \ding{52} & & 20.8 & 31.9 \\
    GFIE~\cite{hu2023gfie} & \ding{52} & gt & \ding{52} & \ding{52} & & 17.7 & 19.8 \\
    GFIE~\cite{hu2023gfie} + 3D & \ding{52} & gt & \ding{52} & \ding{52} & & 16.4 & 17.8 \\
    Toaiari et al.~\cite{toaiari2024upper} & \ding{52} & gt & \ding{52} & & \ding{52} & 15.9 & $-$\\
    GaT~\cite{vuillecard2025enhancing} & & & & \ding{52} & & 15.7 & $-$\\
    GazeD~\cite{catalini2026gazed} & \ding{52} & & & & \ding{52} & 13.6 & $-$\\
    GA3CE~\cite{kawana2025ga3ce} & \ding{52} & pred & & \ding{52} & \ding{52} & 12.3 & 24.5\\
    Pose2Gaze~\cite{hu2024pose2gaze} & & & & & \ding{52} & \uline{11.7} & 19.3\\
    \textit{ST-WSGE (GaT)$^{\ddagger}$}~\cite{vuillecard2025enhancing} & & & & \ding{52} & & \textit{13.0} & \textit{$-$} \\
    \textit{FlexGaze-B$^{*}$}~\cite{li2026flexgaze} & & & & \ding{52} & & \textit{12.1} & \textit{17.6} \\
    \midrule
    \textbf{\methodName (CameraHMR)} & & & & & \ding{52} & 12.2 & \textbf{15.5} \\
    \textbf{\methodName (SAM 3D Body)} & & & & & \ding{52} & \textbf{11.4} & \uline{16.6} \\
    \bottomrule
    \end{tabular}
    \vspace{2pt}
    \\\footnotesize{$-$ not reported and GFIE-trained checkpoint unavailable. Italicised baselines use extra external gaze data: $^{\ddagger}$2D GazeFollow weak supervision; $^{*}$3.24M pseudo-labelled web heads plus eight gaze datasets including GFIE, evaluated on 100\% of both test sets with official checkpoints.}
\end{table}

\subsection{Experimental Setup}
\label{sec:datasets}

We evaluated \methodName on three public 3D gaze benchmarks.

\paragraph{GFIE~\cite{hu2023gfie}.}
GFIE contains 71,779 indoor RGB frames across 61 subjects in daily environments with camera intrinsics, depth maps, and official train, validation, and 6,281-frame test splits.

\paragraph{CAD-120~\cite{koppula2013learning}.}
CAD-120 comprises 1,737 tabletop manipulation frames annotated under GFIE's 3D gaze convention; following prior work~\cite{hu2023gfie,kawana2025ga3ce}, we evaluated GFIE-trained models directly on CAD-120 without fine-tuning to measure zero-shot cross-dataset generalisation.

\paragraph{GAFA~\cite{nonaka2022dynamic}.}
GAFA is a challenging multi-camera surveillance benchmark covering eight subjects across five indoor and outdoor scenes, namely Office, Living Room, Kitchen, Library, and Courtyard, with 240,345 official test frames annotated with ground-truth 3D gaze and 3D head orientation. It features distant subjects, frequent partial occlusion, and $32.5\%$ back-facing views where the subject faces away from the camera with head-to-camera angle exceeding $120^\circ$.

\paragraph{Implementation Details.}
We attached the identical $2.99\text{M}$-parameter \methodName head without architectural changes to two frozen 3D HMR models.
\textbf{\methodName (SAM 3D Body)} uses frozen \textsc{SAM 3D Body}~\cite{yang2026sam3dbody}, pairing a DINOv3-H+ encoder~\cite{simeoni2025dinov3} and MHR body decoder with the native \texttt{c\_head} frame and $8\times 8$ global tokens, adding only $0.31\%$ overhead over $953.1\text{M}$ parameters.
\textbf{\methodName (CameraHMR)} uses frozen \textsc{CameraHMR}~\cite{patel2025camerahmr}, pairing a ViT-H encoder and SMPL body model~\cite{SMPL:2015} with a composed spine-neck-head frame and $8\times 6$ global tokens matching the encoder's aspect ratio; mapping details appear in the supplementary material.

Both variants use $J=20$ non-finger keypoints covering the nose, eyes, ears, shoulders, elbows, wrists, hips, knees, ankles, acromia, and neck, together with $43$ local RoI tokens from an adaptive $5\times 5$ eye grid and two $3\times 3$ wrist grids, $N=2$ pre-norm cross-attention blocks per stream, and $\kappa \in [0.5, 100]$.
We detected a single person crop per frame using SAM~3~\cite{carion2025sam3segmentconcepts}, supplying dataset intrinsics on GFIE and CAD-120 and MoGe-2~\cite{wang2026moge} on GAFA.
All models were trained with AdamW~\cite{loshchilov2017decoupled} using standard single-dataset supervision, and we report three-run averages on main benchmarks to account for training variance; per-run breakdowns appear in the supplementary material.

\paragraph{Baselines and Metrics.}
On GFIE and CAD-120, we compared against depth-lifted 2D gaze-following methods (GazeFollow~\cite{recasens2015they}, Lian et al.~\cite{lian2018believe}, Chong et al.~\cite{chong2020detecting}, GFIE~\cite{hu2023gfie}, GFIE+3D~\cite{kawana2025ga3ce}), head-crop 3D regressors (Rt-Gene~\cite{fischer2018rt}, Gaze360~\cite{kellnhofer2019gaze360}, GaT / ST-WSGE~\cite{vuillecard2025enhancing}, FlexGaze-B~\cite{li2026flexgaze}), and multi-modal 3D pipelines (Toaiari et al.~\cite{toaiari2024upper}, GazeD~\cite{catalini2026gazed}, GA3CE~\cite{kawana2025ga3ce}).
On GAFA, we compared against Dias et al.~\cite{dias2020gaze}, ETH-XGaze~\cite{zhang2020eth}, Gaze360~\cite{kellnhofer2019gaze360}, the GAFA models (single-frame, temporal, and 3D)~\cite{nonaka2022dynamic,kawana2025ga3ce}, GazeD~\cite{catalini2026gazed}, and GA3CE~\cite{kawana2025ga3ce}.
To compare against pose-only decoding on identical 3D skeletons, we also re-trained Pose2Gaze~\cite{hu2024pose2gaze} on our 20-joint \textsc{SAM 3D Body} skeletons, evaluating single-frame Pose2Gaze on all benchmarks and its native 15-frame temporal variant Pose2Gaze$_{\text{temporal}}$ on continuous video.
Following prior work~\cite{hu2023gfie,nonaka2022dynamic}, we evaluated 3D mean angular error (MAE, in degrees) on all benchmarks and projected $\text{MAE}_{\text{2D}}$ on GAFA.

\subsection{Comparison to Baselines}
\label{sec:comparison}

\begin{table}[t]
    \centering
    \caption{Evaluation on the official GAFA test set (MAE$_{\text{3D}}$/MAE$_{\text{2D}}$ in degrees). Best results are in \textbf{bold}, second-best \uline{underlined}.}
    \label{table:gafa}
    \footnotesize
    \begin{tabular}{lcccccc}
    \toprule
    \textbf{Method} & \textbf{Office} & \textbf{Living Room} & \textbf{Kitchen} & \textbf{Library} & \textbf{Courtyard} & \textbf{All} \\
    \midrule
    Fixed bias & 88.0/76.0 & 85.5/76.7 & 86.0/82.4 & 89.0/85.1 & 89.7/88.7 & 88.1/79.7 \\
    Frontal gaze & 22.6/21.9 & 36.6/35.4 & 17.9/19.6 & 27.1/25.8 & 30.5/33.8 & 28.8/28.8 \\
    \midrule
    Dias et al.~\cite{dias2020gaze} & $-$/27.2 & $-$/25.2 & $-$/19.8 & $-$/24.9 & $-$/36.1 & $-$/27.1 \\
    XGaze~\cite{zhang2020eth} & 24.2/23.0 & 42.0/40.9 & 23.3/22.9 & 24.6/22.3 & 30.2/31.9 & 29.2/28.4 \\
    Gaze360~\cite{kellnhofer2019gaze360} & 24.0/19.2 & 41.1/31.3 & 32.4/21.2 & 27.5/20.7 & 28.2/28.3 & 30.4/24.5 \\
    GAFA$_{\text{temporal}}$~\cite{nonaka2022dynamic} & \uline{14.4}/\uline{14.3} & 25.1/22.6 & 20.4/19.6 & 19.8/18.4 & 25.4/\uline{26.9} & 21.7/20.9 \\
    GAFA~\cite{nonaka2022dynamic} & 16.1/15.8 & 26.0/23.2 & 21.1/20.5 & 20.9/19.5 & 27.2/28.5 & 22.9/22.1 \\
    GAFA~\cite{nonaka2022dynamic} + 3D & 20.5/20.3 & 20.6/\textbf{19.3} & \textbf{16.3}/16.3 & 28.5/29.2 & 24.4/\textbf{23.5} & 22.8/22.4 \\
    GazeD~\cite{catalini2026gazed} & 15.8/16.3 & 19.3/\uline{20.6} & 18.2/19.5 & 17.6/16.9 & 25.3/29.1 & 19.5/20.5 \\
    GA3CE~\cite{kawana2025ga3ce} & \textbf{13.5}/\textbf{13.1} & 21.9/23.9 & \uline{16.9}/16.9 & \uline{17.3}/16.3 & 26.2/28.6 & 19.9/20.6 \\
    Pose2Gaze~\cite{hu2024pose2gaze} & 18.3/18.4 & 21.0/22.3 & 20.0/17.0 & 18.7/17.6 & 27.7/29.6 & 21.2/21.3 \\
    Pose2Gaze$_{\text{temporal}}$~\cite{hu2024pose2gaze} & 15.4/15.3 & 20.6/22.4 & 18.6/\textbf{14.7} & 18.7/17.0 & 26.0/\uline{26.9} & 20.4/20.0 \\
    \midrule
    \textbf{\methodName (CameraHMR)} & 15.1/15.0 & \uline{19.2}/22.6 & 19.0/16.7 & 17.6/\uline{15.8} & \textbf{24.0}/27.7 & \uline{19.3}/\uline{19.8} \\
    \textbf{\methodName (SAM 3D Body)} & 14.9/14.7 & \textbf{18.7}/22.1 & 18.2/\uline{16.2} & \textbf{16.3}/\textbf{14.3} & \textbf{24.0}/28.3 & \textbf{18.5}/\textbf{19.2} \\
    \bottomrule
    \end{tabular}
\end{table}

\begin{figure}[t]
    \centering
    \includegraphics[width=\textwidth]{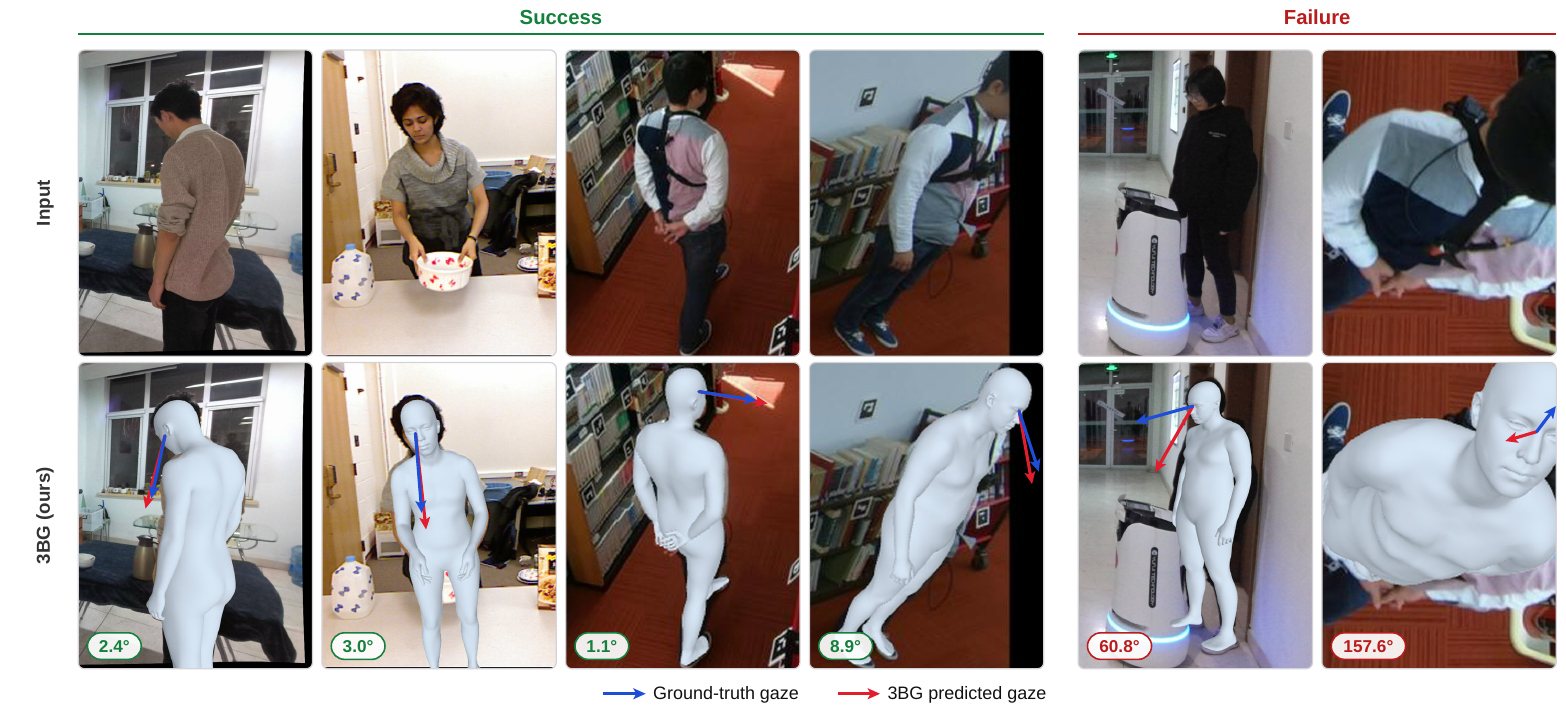}
    \caption{Qualitative 3D gaze and body mesh results of \methodName (\textsc{SAM 3D Body}; top: input crop; bottom: preserved 3D mesh with blue ground-truth and red predicted gaze arrows; angular error in corner). \textbf{Success (left four):} rear three-quarter GFIE ($2.4^\circ$), frontal zero-shot CAD-120 ($3.0^\circ$), full back-facing GAFA ($1.1^\circ$), and truncated-head GAFA ($8.9^\circ$). \textbf{Failure (right two):} rapid saccadic eye shift away from a nearby robot (GFIE, $60.8^\circ$) and reversed upstream 3D body orientation under an extreme overhead view (GAFA, $157.6^\circ$).}
    \label{fig:qualitative}
\end{figure}

\paragraph{GFIE and Zero-Shot CAD-120.}
\cref{table:gfie} reports results on GFIE and zero-shot CAD-120.
Operating on a single person crop with standard GFIE supervision alone, \methodName with \textsc{SAM 3D Body} achieved the best accuracy on GFIE at $11.4^\circ$ and reached $16.6^\circ$ on zero-shot CAD-120, outperforming every compared baseline on both benchmarks.
Using the lighter SMPL-based backbone, \methodName with \textsc{CameraHMR} reached $12.2^\circ$ on GFIE and set the best zero-shot CAD-120 accuracy at $15.5^\circ$, surpassing every compared standard-trained baseline on CAD-120 and ranking second only to our skeleton-matched Pose2Gaze among standard-trained baselines on GFIE, ahead of depth-lifted gaze-following pipelines and multi-modal GA3CE.
Notably, standard-data \methodName with \textsc{SAM 3D Body} also outperformed head-crop models pre-trained on massive external gaze data, beating ST-WSGE at $13.0^\circ$ and FlexGaze-B, which pre-trains on 3.24M pseudo-labelled web heads plus eight gaze datasets, at $12.1^\circ$ on GFIE and $17.6^\circ$ on CAD-120.
Grouping GFIE test frames by face visibility explains why head-crop weak supervision hits a ceiling: FlexGaze-B achieved $11.5^\circ$ on the $87.6\%$ of frames with a detected face, but degraded sharply to $16.6^\circ$ on the remaining $12.4\%$ non-face frames where body posture remains informative, confirming that strong 3D body priors provide stronger occlusion and rear-view robustness than scaling head-crop weak supervision.

\paragraph{GAFA.}
\cref{table:gafa} reports results on the wide-area multi-camera GAFA benchmark, where subjects are often distant, partially occluded, or turned away from the camera.
Trained solely on standard GAFA data, our two \methodName variants ranked first and second overall in both 3D and 2D angular error.
\methodName with \textsc{SAM 3D Body} reached $18.5^\circ$ 3D and $19.2^\circ$ 2D error, improving over GazeD by $1.0^\circ$ / $1.3^\circ$, GA3CE by $1.4^\circ$ / $1.4^\circ$, and Pose2Gaze$_{\text{temporal}}$ by $1.9^\circ$ / $0.8^\circ$, while leading Library in both metrics at $16.3^\circ$ / $14.3^\circ$ and ranking first in 3D on Living Room at $18.7^\circ$ and outdoor Courtyard at $24.0^\circ$.
Even with the lighter backbone, \methodName with \textsc{CameraHMR} reached $19.3^\circ$ 3D and $19.8^\circ$ 2D error, still outperforming GazeD, GA3CE, and Pose2Gaze$_{\text{temporal}}$ without scene context or temporal smoothing.
On the back-facing subset where facial appearance disappears, single-frame \methodName with \textsc{SAM 3D Body} remained accurate at $20.4^\circ$, surpassing both single-frame Pose2Gaze at $22.5^\circ$ and Pose2Gaze$_{\text{temporal}}$ at $21.1^\circ$, confirming that pairing 3D body priors with clean crop-level features stays effective even when subjects face away from the camera.

\paragraph{Effect of the 3D Body Prior.}
Comparing our two frozen HMR backbones across \cref{table:gfie,table:gafa} highlights two broader takeaways.
First, unlike multi-modal pipelines that depend on scene images, depth estimation, and separate head detectors, or head-crop models that require million-scale external gaze pre-training, \methodName achieves state-of-the-art accuracy from a single person crop in one forward pass while keeping the full 3D body mesh intact.
Second, upgrading the frozen prior from \textsc{CameraHMR} to \textsc{SAM 3D Body} reduced in-domain error on GFIE from $12.2^\circ$ to $11.4^\circ$ and on GAFA from $19.3^\circ$ to $18.5^\circ$ without extra gaze labels, showing that stronger 3D human priors directly improve in-domain 3D gaze; conversely, \textsc{CameraHMR} transferred better on zero-shot CAD-120 at $15.5^\circ$ versus $16.6^\circ$, reflecting smaller cross-dataset body-pose bias under CAD-120's tabletop viewpoint.
On identical \textsc{SAM 3D Body} skeletons, \methodName also consistently outperformed pose-only Pose2Gaze across all three benchmarks, confirming the benefit of combining 3D body priors with clean visual features.

\paragraph{Qualitative Results.}
\cref{fig:qualitative} shows qualitative predictions of \methodName (\textsc{SAM 3D Body}) across all three benchmarks.
On the left, \methodName recovered accurate 3D gaze alongside untouched 3D body meshes across frontal tabletop manipulation at $3.0^\circ$, as well as rear three-quarter at $2.4^\circ$, fully back-facing at $1.1^\circ$, and truncated-head at $8.9^\circ$ views where facial appearance was unseen.
On the right, two failures highlight key boundaries: in GFIE ($60.8^\circ$), a rapid eye-only saccade away from a nearby robot outpaced static head and body posture, as fixation frames dominate training data; in GAFA ($157.6^\circ$), an extreme overhead view flipped the frozen HMR body orientation by $180^\circ$, propagating upstream pose failure directly through $\mathbf{R}_{\text{head}}$.
Additional qualitative and video results appear in the supplementary material.

\subsection{Ablation Study}
\label{sec:ablation}

\begin{table}[t]
    \centering
    \caption{Single-factor ablations on GFIE and zero-shot CAD-120 (paired single-run 3D MAE in degrees on \textsc{SAM 3D Body}; $\Delta$ vs.\ full \methodName; $^{*}$95\% cluster-bootstrap confidence interval excludes zero).}
    \label{table:ablation}
    \footnotesize
    \begin{tabular}{@{}lcc@{}}
    \toprule
    \textbf{Variant} & \textbf{GFIE $\downarrow$} & \textbf{CAD-120 $\downarrow$} \\
    \midrule
    \textbf{\methodName (Full)} & \textbf{11.08} & 16.57 \\
    \midrule
    Body-only & 12.03 \,(+0.95$^{*}$) & 17.63 \,(+1.06$^{*}$) \\
    Visual-only & 11.91 \,(+0.83$^{*}$) & 16.10 \,($-$0.47) \\
    Single-stream & 11.70 \,(+0.62) & \textbf{16.07} \,($-$0.50) \\
    w/o Cross-attention & 11.38 \,(+0.30) & 17.45 \,(+0.88$^{*}$) \\
    w/o Head frame & 11.54 \,(+0.46) & 17.33 \,(+0.76$^{*}$) \\
    w/o Eye/wrist RoIs & 11.91 \,(+0.83$^{*}$) & 16.99 \,(+0.42$^{*}$) \\
    w/o Global grid & 11.26 \,(+0.18) & 17.28 \,(+0.71) \\
    \midrule
    w/o vMF loss & 11.59 \,(+0.51$^{*}$) & 17.35 \,(+0.78$^{*}$) \\
    w/o PoE fusion & 11.22 \,(+0.14) & 16.79 \,(+0.22) \\
    \bottomrule
    \end{tabular}
\end{table}

\begin{table}[t]
    \centering
    \caption{Temporal modelling across all three benchmarks and per-frame error persistence on GFIE and GAFA. \textbf{(a)} 3D MAE comparing single-frame and temporal models. \textbf{(b)} Fraction of large single-frame errors ($\ge 20^\circ$) occurring in sustained $\ge 15$-frame runs versus isolated single-frame spikes; CAD-120 annotations are provided at every fifth frame, so its run lengths are not directly comparable with those of GFIE and GAFA.}
    \label{table:temporal}
    \footnotesize
    \setlength{\tabcolsep}{4pt}
    \begin{tabular}{@{}lccc@{}}
    \toprule
    \textbf{Method / Error Persistence} & \textbf{GFIE} & \textbf{CAD-120} & \textbf{GAFA} \\
    \midrule
    \multicolumn{4}{@{}l}{\textit{(a) Single-frame vs.\ temporal 3D MAE ($^\circ\downarrow$)}} \\
    \textbf{\methodName (single frame)} & \textbf{11.4} & 16.6 & \textbf{18.5} \\
    \quad + Causal GRU (7-frame) & 12.5 & \textbf{16.2} & 19.6 \\
    Pose2Gaze & 11.7 & 19.3 & 21.2 \\
    Pose2Gaze$_{\text{temporal}}$ & 12.5 & 18.5 & 20.4 \\
    \midrule
    \multicolumn{4}{@{}l}{\textit{(b) Large gaze errors ($\ge 20^\circ$) in single-frame \methodName}} \\
    Persistent runs ($\ge 15$ frames) & 66.5\% & $-$ & 70.8\% \\
    Isolated spikes (1 frame) & 3.8\% & $-$ & 3.6\% \\
    \bottomrule
    \end{tabular}
\end{table}

\paragraph{Design Choices.}
\cref{table:ablation} evaluates the main design choices in \cref{sec:method} via single-factor ablations on GFIE and zero-shot CAD-120; because multi-run training on 518k-frame GAFA is computationally expensive, ablations used a single matched run on GFIE and CAD-120.
Removing visual features in \emph{Body-only} increased error by $0.95^\circ$ on GFIE and $1.06^\circ$ on CAD-120, yet even this pixel-free stream reached $12.03^\circ$ on GFIE, matching million-scale FlexGaze-B at $12.1^\circ$.
Removing the skeleton in \emph{Visual-only} or merging both modalities in \emph{Single-stream} yielded slightly lower CAD-120 error at $16.10^\circ$ and $16.07^\circ$, while degrading GFIE by $0.83^\circ$ and $0.62^\circ$, suggesting that separated dual-stream decoding achieves the strongest overall balance.
Replacing cross-attention with MLP pooling or predicting in camera coordinates degraded GFIE and hurt zero-shot CAD-120 by $0.88^\circ$ and $0.76^\circ$, demonstrating their importance for cross-dataset transfer.
Dropping \emph{Eye/wrist RoIs} degraded GFIE by $0.83^\circ$ and CAD-120 by $0.42^\circ$, whereas dropping the \emph{Global grid} mainly degraded CAD-120 by $0.71^\circ$, showing complementary local and contextual roles.

Finally, replacing vMF supervision with standard cosine regression increased error by $0.51^\circ$ on GFIE and $0.78^\circ$ on CAD-120.
Replacing only PoE with equal-weight averaging isolated two gains: per-branch vMF supervision improved directional learning alone by $0.37^\circ$ on GFIE and $0.56^\circ$ on CAD-120, while PoE added modest gains on GFIE and CAD-120 and larger gains on the harder wide-area GAFA benchmark, reducing error by $0.31^\circ$ on \textsc{SAM 3D Body} and $0.51^\circ$ on \textsc{CameraHMR}.
Overall, these ablations support the core architectural and supervision choices in \cref{sec:method}, showing that separated dual-stream decoding in the head frame with vMF PoE fusion delivers the strongest balance of in-domain accuracy and cross-dataset generalisation.

\paragraph{Effect of Temporal Modelling.}
Prior temporal gaze models such as GAFA$_{\text{temporal}}$ and Pose2Gaze$_{\text{temporal}}$ aggregate video windows, including future frames, using recurrent and convolutional encoders, respectively.
To test whether causal temporal aggregation similarly helps \methodName, we trained a residual causal 7-frame GRU over frozen \methodName features across all three benchmarks (\cref{table:temporal}a).
Adding the GRU degraded both GFIE from $11.4^\circ$ to $12.5^\circ$ and GAFA from $18.5^\circ$ to $19.6^\circ$ by $+1.1^\circ$ while slightly aiding CAD-120 from $16.6^\circ$ to $16.2^\circ$, whereas single-frame \methodName outperformed Pose2Gaze$_{\text{temporal}}$ across every dataset.
\cref{table:temporal}b explains why: temporal filters suppress brief jitter, yet on GFIE and GAFA $66.5\%$ and $70.8\%$ of large single-frame gaze errors ($\ge 20^\circ$) persisted continuously for at least 15 frames, compared with only $3.8\%$ and $3.6\%$ isolated spikes.
Evaluating frozen \textsc{SAM 3D Body} head orientation directly against GAFA ground truth indicated that, on GAFA, this persistence stems largely from upstream pose bias: mean head-pose error reached $19.0^\circ$, with $80.5\%$ of $\ge 30^\circ$ errors lasting at least 15 frames versus $2.1\%$ isolated spikes.
These persistent errors suggest that further gains on GFIE and GAFA depend on improving upstream 3D HMR poses, with limited benefit from post-hoc smoothing.

\subsection{Analysis of Gaze and Body-Part Cues}
\label{sec:body_parts}

\begin{figure}[t]
    \centering
    \includegraphics[width=0.5\columnwidth]{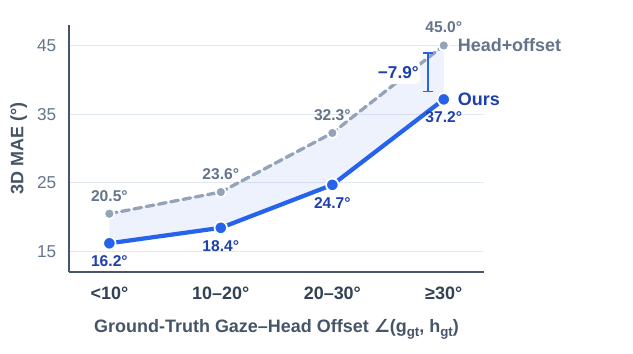}
    \caption{GAFA 3D MAE grouped by true gaze-head angle $\angle(\mathbf{g}_{\text{gt}}, \mathbf{h}_{\text{gt}})$ (\methodName vs.\ head-only baseline). Gain widens from $4.3^\circ$ to $7.9^\circ$ at $\ge 30^\circ$.}
    \label{fig:decoupling}
\end{figure}

\begin{table}[t]
    \centering
    \caption{Body-part 3D alignment within $30^\circ$ of gaze (Align., \%) and inference-time masking error change ($\Delta$ 3D MAE in degrees vs.\ clean: $11.4^\circ$ GFIE, $16.6^\circ$ CAD-120, $18.5^\circ$ GAFA) on \methodName with \textsc{SAM 3D Body}. $^{\dagger}$Alignment uses the eye-to-wrist vector closer to ground-truth gaze; masking hides both hands. \textbf{Bold}: highest alignment and largest occlusion drop per benchmark.}
    \label{table:body_cues}
    \footnotesize
    \setlength{\tabcolsep}{3pt}
    \begin{tabular}{@{}lcccccc@{}}
    \toprule
    & \multicolumn{2}{c}{\textbf{GFIE}} & \multicolumn{2}{c}{\textbf{CAD-120}} & \multicolumn{2}{c}{\textbf{GAFA}} \\
    \cmidrule(lr){2-3} \cmidrule(lr){4-5} \cmidrule(lr){6-7}
    \textbf{Body Part} & \textbf{Align.} & \textbf{$\Delta$} & \textbf{Align.} & \textbf{$\Delta$} & \textbf{Align.} & \textbf{$\Delta$} \\
    \midrule
    Head & 57.2 & \textbf{+2.1} & 8.5 & \textbf{+5.7} & \textbf{73.5} & \textbf{+5.6} \\
    Torso & 18.9 & +0.9 & 6.0 & $-$0.2 & 53.9 & +1.5 \\
    Hands$^{\dagger}$ & \textbf{64.5} & +0.2 & \textbf{86.0} & +0.1 & 1.7 & $-$0.1 \\
    \bottomrule
    \end{tabular}
\end{table}

\paragraph{Predicted Gaze versus Head Orientation.}
A common concern in body-centric gaze estimation is whether the model merely approximates head orientation.
On GAFA, the only benchmark with 3D head-pose ground truth, we grouped frames by true gaze-head angle (\cref{fig:decoupling}) and compared \methodName against a head-only baseline using frozen HMR head direction plus the constant training-set offset.
Even at small offsets below $10^\circ$, \methodName beat this baseline by $4.3^\circ$, achieving $16.2^\circ$ versus $20.5^\circ$.
At $20\text{--}30^\circ$ and $\ge 30^\circ$, the head-only baseline degraded to $32.3^\circ$ and $45.0^\circ$, while \methodName held error at $24.7^\circ$ and $37.2^\circ$, widening its gain to $7.9^\circ$ and showing that \methodName does more than copy the estimated head direction.

\paragraph{Which Body Parts Inform Gaze?}
To identify which body parts inform gaze across activities, \cref{table:body_cues} pairs two analyses on \methodName with \textsc{SAM 3D Body} for the head, torso, and hands: how often each reconstructed 3D body cue pointed within $30^\circ$ of true gaze, and how much error changed when masking that region in the input image.
Masking the head caused the largest degradation on every benchmark, raising error by $2.1^\circ$ on GFIE, $5.7^\circ$ on CAD-120, and $5.6^\circ$ on GAFA: head orientation aligned closely with gaze in indoor and locomotion scenes at $57.2\%$ and $73.5\%$, and even when pitched downward on tabletop CAD-120 with $8.5\%$ 3D alignment, the head still supplied facial cues and anchored $\mathbf{R}_{\text{head}}$, confirming its primary role.
Hands and wrists showed a striking contrast between geometric correlation and occlusion robustness: although they aligned strongly with gaze during manipulation at $86.0\%$ on CAD-120 and $64.5\%$ on GFIE versus $1.7\%$ on GAFA, masking the hands in the image produced negligible error changes of $+0.2^\circ$, $+0.1^\circ$, and $-0.1^\circ$, showing that strong geometric alignment does not imply reliance on hand pixels.
Conversely, torso cues scaled clearly with whole-body locomotion: on tabletop CAD-120, torso alignment stayed at $6.0\%$ and torso masking changed error by $-0.2^\circ$, and indoor GFIE showed low alignment at $18.9\%$ with a modest $+0.9^\circ$ change, whereas on locomotion-heavy GAFA torso alignment jumped to $53.9\%$ and torso masking degraded accuracy by $1.5^\circ$.
Taken together, the cues that align with gaze shift from the head and hands in manipulation to the head and torso in locomotion, while predictions remained stable under local hand masking.

\paragraph{Adaptive Fusion under Visual Degradation.}
Because \methodName fuses its skeleton and visual streams via predicted confidences (\cref{sec:method}), we tested on GAFA whether it shifts weight toward body posture when the face disappears.
Across viewing angles, the body stream's fusion weight rose smoothly from $29\%$ in frontal $0\text{--}60^\circ$ views to $38\%$ in back-facing $>120^\circ$ views.
Under full head masking, visual-branch error jumped from $19.5^\circ$ to $26.8^\circ$ with a $40\%$ confidence drop, while the body branch rose modestly from $21.7^\circ$ to $25.5^\circ$ with steady confidence.
The body share rose from $30\%$ to $41\%$, and the fused error of $24.1^\circ$ was lower than that of either branch.
These results confirm that pure per-branch vMF supervision adapts branch confidence under visual degradation without learned gating heuristics or concentration regularisation, enabling closed-form PoE fusion to fall back smoothly onto the steadier 3D body prior whenever visual cues degrade.

\section{Discussion}
\label{sec:discussion}

\paragraph{3D Body Priors as a Rich Source of Gaze Cues.}
Prior 3D gaze estimation treated gaze mainly as a facial-appearance or scene-saliency task, viewing body posture as auxiliary context when faces disappear.
Our findings challenge this assumption: pretrained 3D human body priors already encode substantial, actionable 3D gaze cues on their own.
With the HMR backbone frozen and standard single-dataset supervision alone, decoding from 3D body geometry and pre-regression features surpasses multi-modal scene-and-depth pipelines as well as weakly supervised or million-scale head-crop models~\cite{vuillecard2025enhancing,li2026flexgaze}.
While head-crop weak supervision helps on frontal faces, it hits a bottleneck once facial cues vanish; whole-body coordination stays visible across views and shifts with activity, from head and hand coordination in manipulation to head and torso heading in locomotion.
Because these cues reside in standard HMR outputs, our lightweight \methodName decoder transfers unchanged between \textsc{CameraHMR} and \textsc{SAM 3D Body}, and upgrading the frozen prior yields immediate in-domain gains on GFIE, from $12.2^\circ$ to $11.4^\circ$, and on GAFA, from $19.3^\circ$ to $18.5^\circ$, without extra gaze labels.

\paragraph{Implications for Digital Humans and Embodied Robotics.}
Recovering accurate 3D gaze alongside the untouched 3D body mesh from a single crop in one pass benefits both graphics and robotics.
For virtual reality, telepresence, and character animation, this removes separate face detectors and mesh alignment when animating coherent eye-head-body avatars~\cite{ruhland2015review}, preserving stable gaze across occluded and back-facing motion.
For embodied robotics, visuomotor and humanoid policies increasingly use gaze as a compact signal of human visual intent~\cite{chen2026roboline,li2026gazevla}, yet data scaling remains bottlenecked by wearable eye trackers and motion-capture systems~\cite{nymeria24,nymeriaplus26} despite clear scaling gains~\cite{zheng2026egoscale}.
Extracting synchronised 3D body pose and gaze from third-person videos turns everyday video into scalable training data supplying whole-body motion and gaze-encoded intent for robot policy learning.

\paragraph{Limitations and Future Work.}
First, upstream pose errors in the frozen HMR backbone propagate directly into gaze (\cref{fig:qualitative}, right), and cross-dataset pose bias varies across HMR models; stronger, better-calibrated 3D human foundation models can be swapped in under the identical decoder.
Second, rapid eye-only saccades decoupled from posture (\cref{fig:qualitative}, second from right) reflect human visual behaviour rather than missing scene geometry.
Their practical impact differs by domain: robot policies primarily rely on task-directed intent and sustained fixations coupled to body coordination, whereas digital humans require realistic saccadic behaviour; conditioning probabilistic or generative eye-movement models on \methodName's vMF distribution is a promising direction for animation.
Third, because single-frame HMR errors on wide-area video appear mainly as persistent multi-frame orientation bias, with $80.5\%$ of large errors lasting at least 15 frames, overcoming this ceiling requires temporal 4D HMR backbones that address these sustained errors.

\section{Conclusion}
\label{sec:conclusion}

We presented 3D Body Gaze (\methodName), a lightweight, backbone-agnostic dual-stream gaze decoder that extends frozen pretrained 3D HMR models to jointly recover 3D body meshes and gaze.
Operating on a single person crop in the canonical head frame, \methodName pairs a pixel-free 3D skeleton stream with a clean visual stream under pure per-branch vMF supervision and closed-form spherical fusion, leaving the 3D body mesh untouched.
With standard single-dataset supervision alone, \methodName with \textsc{SAM 3D Body} surpasses every compared baseline at $11.4^\circ$ on GFIE, $16.6^\circ$ on zero-shot CAD-120, and $18.5^\circ$ on GAFA, while \methodName with \textsc{CameraHMR} reaches $12.2^\circ$, $15.5^\circ$, and $19.3^\circ$, leading CAD-120, surpassing every compared standard-trained baseline on GAFA, and ranking second only to our skeleton-matched Pose2Gaze on GFIE.
Jointly recovering 3D body pose and gaze from third-person video in one pass provides a drop-in interface for avatar animation and scalable robot learning.

\bibliographystyle{ACM-Reference-Format}
\bibliography{sample-bibliography}

\end{document}